\documentclass[letterpaper]{article}
\usepackage{aaai2027}
\usepackage[hyphens]{url}
\usepackage{graphicx}
\usepackage{natbib}
\usepackage{caption}
\usepackage{booktabs}
\usepackage{amsmath}
\usepackage{amssymb}
\title{From Correspondence to Pose: Semantic Canonical Fields for Category-Level Object Pose Estimation}
\author{
    Yihan Chen\textsuperscript{\rm 1},
    Huan Ren\textsuperscript{\rm 1},
    Wenfei Yang\textsuperscript{\rm 1}\thanks{Corresponding author: yangwf@ustc.edu.cn},
    Tianzhu Zhang\textsuperscript{\rm 1}
}
\affiliations{
    \textsuperscript{\rm 1}National Key Laboratory of Deep Space Exploration/School of Information Science and Technology,\\
    University of Science and Technology of China, Hefei, China
}

\begin{document}
\maketitle

\begin{abstract}
Category-level 6D object pose estimation commonly predicts camera--NOCS
correspondences and recovers pose from them. Under intra-category variation,
however, recurring visual patterns support nearby canonical regions rather
than a unique coordinate. Moreover, low pointwise NOCS error does not
guarantee that the resulting correspondences are geometrically useful for
pose recovery. We present Field2Pose, a framework that carries
training-derived canonical evidence from correspondence prediction into pose
recovery. Its Semantic Canonical Field (SCF) organizes visual descriptor
prototypes and training support reliability at fixed NOCS sites. Each
observed point softly queries SCF, and an observation-conditioned predictor
combines the retrieved regional evidence with point features to predict an
instance-specific NOCS coordinate. To preserve the evidence supporting each
correspondence, a shared projection jointly aggregates camera geometry,
predicted NOCS, and field evidence into pair--evidence triplets.
Field-guided continuous calibration then weights these pairs using local
compatibility, aligned field reliability, and global set context for
differentiable $\operatorname{Sim}(3)$ recovery. Experiments show that SCF improves dense NOCS prediction, while fixed-NOCS interventions demonstrate that pointwise coordinate quality does not fully determine the pose utility of a correspondence set.  On HouseCat6D, Field2Pose achieves the best IoU75 and all four
rotation--translation criteria among compared methods. The code is available at \mbox{\pdfstartlink attr{/Border [0 0 0]} user{/Subtype /Link /A << /S /URI /URI (https://github.com/Cyhhzo02/Field2Pose) >>}\url{github.com/Cyhhzo02/Field2Pose}\pdfendlink}.\par\vspace{-\baselineskip}
\end{abstract}


\section{Introduction}
\label{sec:introduction}

Category-level 6D object pose estimation recovers the pose and metric size of
an unseen instance without access to its exact CAD model at test time~\cite{wang2019normalized}. A common approach predicts correspondences from an RGB-D observation to Normalized Object Coordinate Space (NOCS), and then estimates pose from the resulting camera--NOCS point pairs~\cite{wang2019normalized,ren2025learning}. 
Under intra-category variation, such correspondence estimation remains
ambiguous: semantically corresponding regions may occupy different locations
in NOCS across instances, whereas similar local geometry may arise from
different object parts~\cite{wan2023socs,ren2025learning}.
Pretrained visual features provide semantic cues beyond local geometry and
have been incorporated into instance-level
representations~\cite{chen2024secondpose,ren2025learning,li2025gcepose}.
However, in these formulations, recurring category evidence remains embedded
in instance-level representations rather than being explicitly organized and
directly queryable in canonical space.

\begin{figure}[!t]
  \centering
      \includegraphics[width=0.97\linewidth]{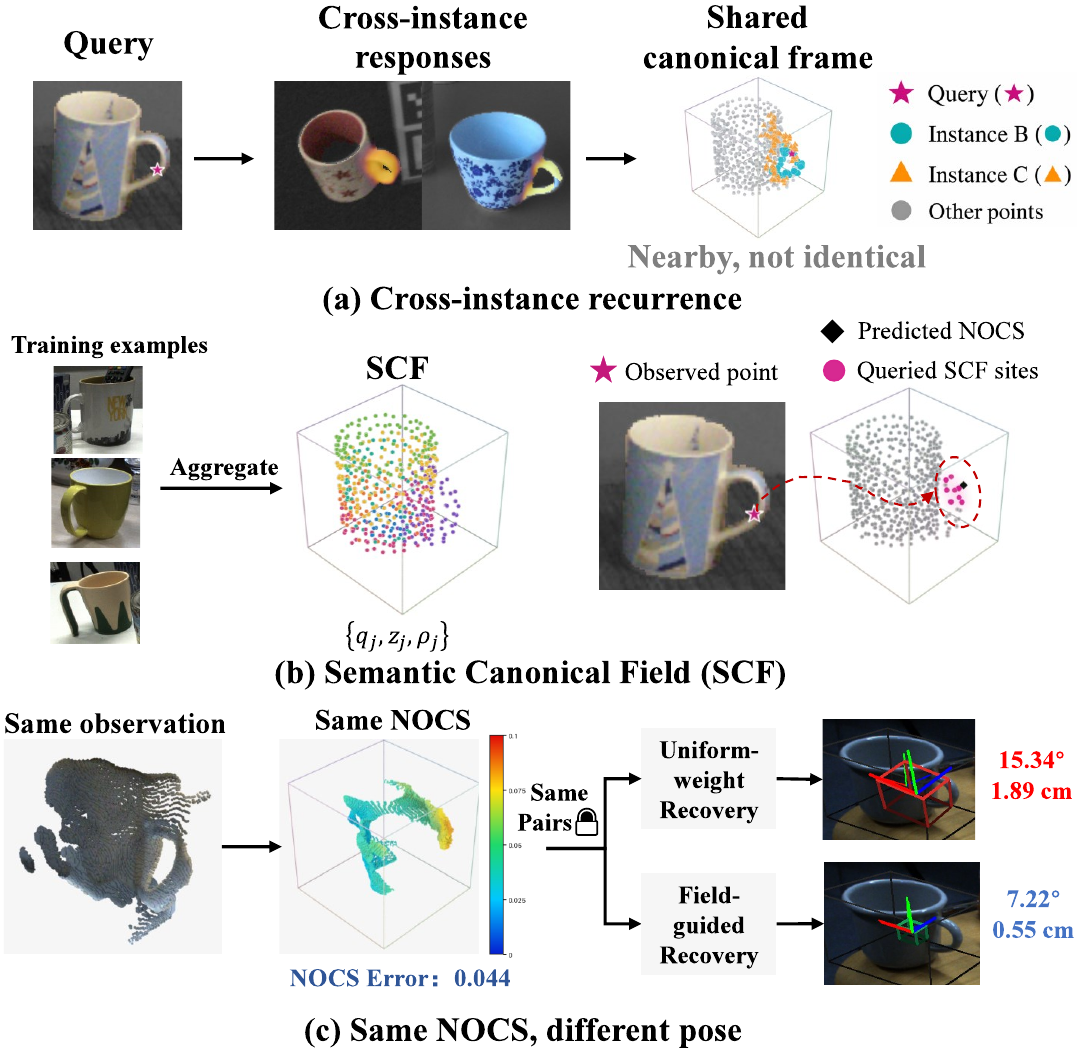} 
    \caption{Motivation and overview.
    (a) A local descriptor recurs across instances, but its responses occupy
    nearby rather than identical locations in a shared canonical frame.
    (b) SCF aggregates such training evidence at canonical sites and is softly
    queried to guide a separate predictor of instance-specific NOCS; colors
    denote shared-PCA descriptor projections.
    (c) With the observation, dense NOCS, and camera--NOCS pairs fixed, uniform
    and field-guided recovery yield different poses, exposing the
    correspondence-to-pose gap.}
  \label{fig:motivation}
\end{figure}

As illustrated in Fig.~\ref{fig:motivation}(a), a local descriptor sampled from a mug handle produces high responses on semantically corresponding handle regions of other instances. 
Mapping these response regions to ground-truth NOCS shows that they occupy nearby but non-identical canonical locations. 
This observation suggests that cross-instance semantics are region-consistent
but coordinate-inexact: they identify a canonical neighborhood without fixing
a unique instance-independent coordinate.

We therefore explicitly organize recurring visual evidence in canonical space.
As illustrated in Fig.~\ref{fig:motivation}(b), we introduce a
\emph{Semantic Canonical Field} (SCF). It organizes training-derived visual
descriptor prototypes together with their training support reliability at
canonical sites in the existing NOCS space. At inference, each observed point
softly queries relevant SCF sites to retrieve regional evidence. A separate
dense predictor combines this evidence with point-level observation features
to predict an instance-specific NOCS coordinate.
By making training-derived category evidence directly queryable, SCF improves
instance-specific NOCS prediction.

The role of canonical evidence, however, does not end once an NOCS coordinate
is predicted. An SCF query returns both regional guidance for coordinate
prediction and evidence about how the resulting correspondence is supported
by the category field. The former helps determine where an observation maps;
the latter remains useful for deciding how strongly the resulting pair should
influence pose recovery. This distinction matters because dense NOCS
supervision evaluates coordinates pointwise, whereas pose is estimated from
the correspondence set as a whole. Consequently, improved pointwise
correspondence accuracy does not necessarily yield a better pose, because
individually plausible pairs need not contribute equally to a common
similarity transformation. The issue is therefore not limited to detecting
gross outliers; it also concerns the graded geometric utility of the retained
pairs. Figure~\ref{fig:motivation}(c) makes this distinction explicit: even
with the same dense NOCS prediction and camera--NOCS pair set, changing pair
contributions produces different pose estimates. We refer to this mismatch
between pointwise correspondence quality and set-level geometric utility as the
\emph{correspondence-to-pose gap}.

This gap motivates preserving the retrieved field evidence with each
camera--NOCS pair, so that the same canonical evidence that guides NOCS
prediction can also guide set-level geometric recovery. Following this
principle, we present Field2Pose. An evidence-aligned projection uses shared
projection weights to jointly aggregate camera geometry, predicted NOCS, point
features, and field evidence into sparse pair--evidence triplets, thereby
preserving pair--evidence identity. Field-guided pair calibration then combines
local camera--NOCS compatibility, aligned field reliability, and global set
context to predict continuous pair weights. A differentiable weighted
similarity solver estimates pose from the calibrated pair set.

\begin{itemize}
\item We introduce SCF, a training-derived category field that organizes visual
descriptor prototypes and training support reliability at canonical sites in
the existing NOCS space, providing queryable regional evidence for
instance-specific NOCS prediction.

\item Through controlled correspondence analyses and a fixed-NOCS
intervention, we demonstrate a correspondence-to-pose gap between pointwise
coordinate accuracy and set-level geometric utility for pose estimation.

\item We develop evidence-aligned pose recovery that preserves pair--evidence
identity through shared projection weights and uses field-guided continuous
calibration for differentiable weighted $\operatorname{Sim}(3)$ recovery.
\end{itemize}
\section{Related Work}
\label{sec:related_work}

\paragraph{Canonical Correspondence Representations.}
NOCS defines a category-shared normalized coordinate space and predicts
camera-to-canonical correspondences for pose and size recovery
\cite{wang2019normalized}. Prior-based methods deform category-level shape
priors to reconstruct instance geometry and establish correspondences
\cite{tian2020shape,chen2021sgpa,lin2022dpdn}. PriorPose jointly predicts
NOCS correspondences and canonical shape deformation from a category prior
\cite{chen2026priorpose}. ComPose integrates point-cloud completion into
pose estimation \cite{ren2026compose}. IST-Net and Query6DoF encode category
knowledge through implicit transformations or sparse queries
\cite{liu2023istnet,wang2023query6dof}. SOCS and SpherePose instead redesign
the canonical representation to reduce semantic or shape inconsistency
\cite{wan2023socs,ren2025learning}. SCF retains the original NOCS
definition: fixed canonical sites store training-derived descriptor prototypes
and training support reliability, while a separate observation-conditioned
head predicts instance-specific NOCS.

\paragraph{Semantic Category Representations.}
Pretrained semantic cues have been incorporated into category-level pose
through dual-stream feature fusion, global context enhancement, and
instance-conditioned prototype or topology aggregation
\cite{chen2024secondpose,li2025gcepose,liu2026tsmpose}.
These approaches primarily use semantic cues to enhance the representation
constructed for the current input. Beyond pose estimation, Neural Descriptor
Fields learn continuous equivariant category descriptors, while Common3D and
Morpheus learn feature-bearing morphable category templates
\cite{simeonov2022neural,sommer2025common3d,sommer2026category}. In contrast, SCF
aggregates point-aligned visual descriptors from training observations at
fixed sites in the existing NOCS space. It thereby provides a persistent,
directly queryable category representation for RGB-D correspondence
prediction, without test-instance CAD matching, inverse rendering, or
deformable-mesh reconstruction.

\paragraph{Correspondence-Based Pose Recovery.}
Classical robust estimation uses sample consensus~\cite{fischler1981random}
or iteratively reweights residuals under a robust loss
\cite{huber1964robust,holland1977robust}. Differentiable RANSAC learns
hypothesis selection~\cite{brachmann2017dsac}. Learning-based pose estimation
and registration use correspondence confidence and geometric relations
to guide alignment
\cite{choy2020dgr,bai2021pointdsc,chen2025structureaware,li2026pgcr}.
AG-Pose and KeyPose improve sparse correspondence prediction through adaptive
keypoints and geometric relation modeling
\cite{lin2024agpose,yu2025keypose}. SpotPose predicts outlier scores and
removes unreliable camera--NOCS pairs before analytic fitting
\cite{ren2025spotpose}. Field2Pose instead focuses on the
correspondence-to-pose interface: shared projection weights preserve
pair--evidence identity, and the aligned canonical evidence continuously
calibrates each pair during differentiable similarity recovery.
  
  \section{Method}
  \label{sec:method}
  
  \subsection{Problem Formulation and Overview}
  \label{sec:method_overview}

    \begin{figure*}[!t]
    \centering
  \includegraphics[width=0.973\linewidth]{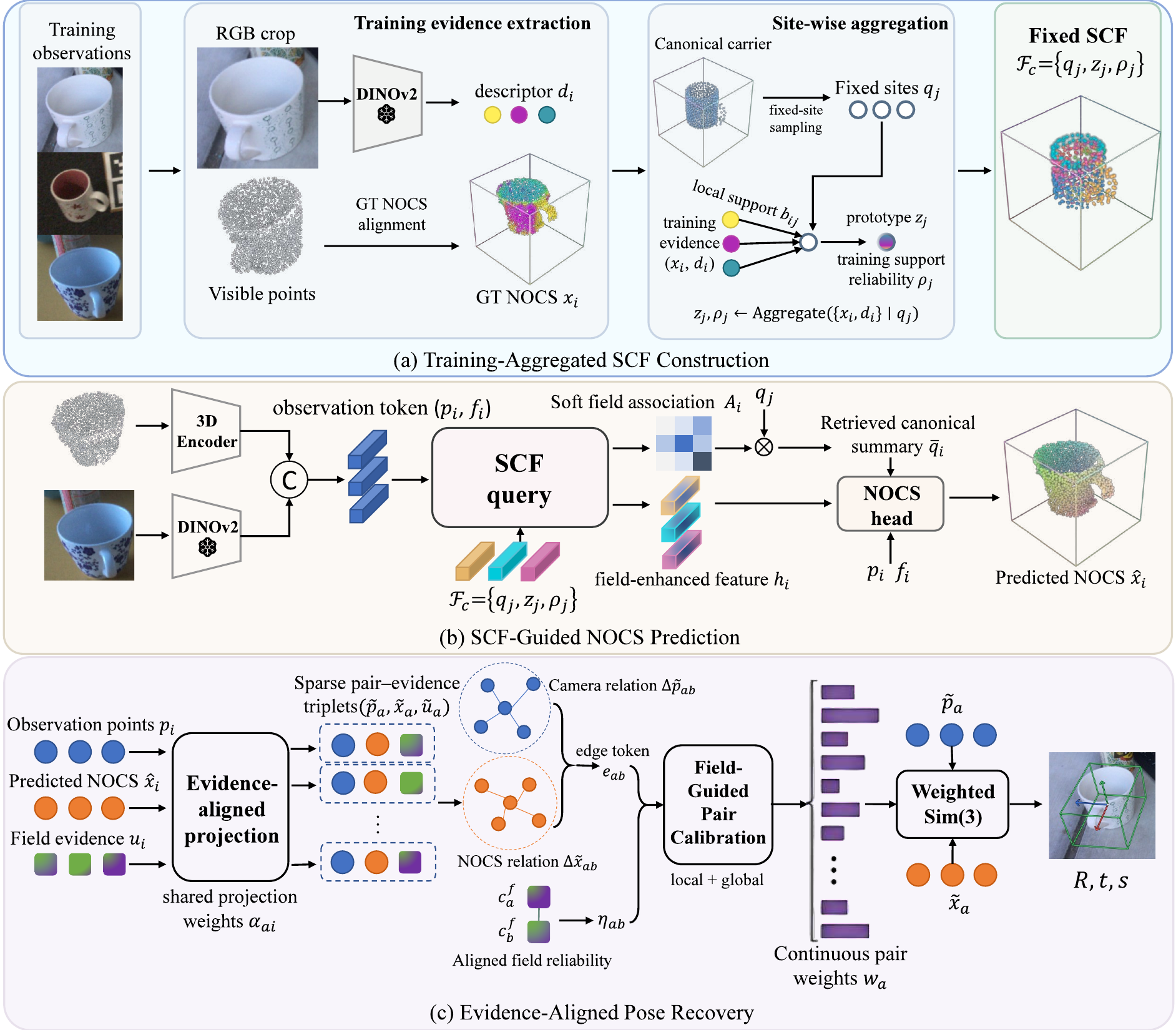} 
  \caption{Overview of Field2Pose.
  (a) Point-aligned training descriptors are mapped to ground-truth NOCS and
  aggregated at fixed canonical sites into SCF prototypes and training support
  reliability.
  (b) Each observed point softly queries SCF, and the retrieved evidence guides
  a separate predictor of its instance-specific NOCS coordinate.
  (c) Evidence-aligned projection preserves pair--evidence identity,
  field-guided calibration predicts continuous pair weights for weighted
  $\operatorname{Sim}(3)$ recovery, and an aspect head converts the recovered
  scale to anisotropic size.}
    \label{fig:fft}
  \end{figure*}
  
  \paragraph{Task definition.}
  Given an RGB-D image, camera intrinsics, an instance mask, and a category
  label $c$, we extract an RGB crop $\mathbf{I}\in\mathbb{R}^{H\times W\times3}$.
  Back-projecting and sampling the masked depth yields a partial point cloud
  $\mathbf{P}=\{\mathbf{p}_i\}_{i=1}^{N}\in\mathbb{R}^{N\times3}$.
  From $\mathbf{I}$, $\mathbf{P}$, and $c$, we estimate rotation
  $\mathbf{R}\in SO(3)$, translation $\mathbf{t}\in\mathbb{R}^{3}$, and size
  $\mathbf{s}\in\mathbb{R}^{3}$.
  
  \paragraph{Overview.}
  Field2Pose comprises three stages, as illustrated in Figure~\ref{fig:fft}. We first aggregate recurring
  training semantics into a fixed SCF in NOCS. Each observed point then queries this
  field to predict an instance-specific NOCS coordinate. Finally, a shared projection keeps field
  evidence aligned with camera--NOCS pairs, and field-guided calibration
  predicts their continuous weights for weighted
  $\operatorname{Sim}(3)$ recovery. Thus, one evidence path connects
  training-derived canonical semantics to correspondence prediction and pose
  recovery.

  \subsection{Semantic Canonical Field Construction}
  \label{sec:scf_construction}
  
  Semantically corresponding patterns recur within nearby canonical regions,
  while their exact NOCS locations vary across instances. We therefore store
  such recurrence as regional evidence at fixed canonical sites, rather than
  as instance-independent coordinates. For category $c$, the resulting SCF is
  
  \begin{equation}
      \mathcal{F}_{c}
      =\{(\mathbf{q}_{j},\mathbf{z}_{j},\rho_{j})\}_{j=1}^{K},
      \label{eq:scf_definition}
  \end{equation}
  
  where $\mathbf{q}_{j}\in\mathbb{R}^{3}$ is a canonical site,
  $\mathbf{z}_{j}\in\mathbb{R}^{C}$ is its visual descriptor prototype, and
  $\rho_j\in[0,1]$ is its training support reliability. The site location
  $\mathbf{q}_j$ indexes where category evidence is stored; it is neither
  test-instance geometry nor the final NOCS coordinate of an observed point.
  
  \paragraph{Training evidence extraction.}
  A frozen DINOv2 encoder~\cite{oquab2024dinov2} provides a point-aligned image
  descriptor for each visible training point. One shared PCA followed by $\ell_2$
  normalization gives $\mathbf{d}_i\in\mathbb{R}^{C}$, while the ground-truth
  pose and size map the point to $\mathbf{x}_i$ in NOCS. We collect these
  pairs as $\Omega_c=\{(\mathbf{x}_i,\mathbf{d}_i)\}$.
  
  \paragraph{Site-wise aggregation.}
  Following the category shape-prior convention of
  SPD~\cite{tian2020shape}, we use a training-derived category shape prior to
  define $K$ fixed canonical sites $\{\mathbf{q}_j\}$ in NOCS. The prior only
  defines site locations; their descriptor prototypes and reliabilities are
  aggregated from training observations. Each training pair contributes to
  its $k$ nearest sites through a local sparse support weight $b_{ij}$,
  yielding normalized observation occupancy $o_j$:
  
  \begin{equation}
    \begin{aligned}
      b_{ij}
      &=
      \mathbb{I}[j\in\mathcal{N}_{k}(\mathbf{x}_i)]
      \exp\!\left(
      -\frac{\lVert\mathbf{x}_i-\mathbf{q}_j\rVert_2^2}{\tau_b}\right),\\
      m_j
      &=\sum_{i\in\Omega_c}b_{ij},
      \qquad
      o_j=\frac{m_j}{\max_l m_l}.
    \end{aligned}
      \label{eq:scf_training_support}
  \end{equation}

  Here $\mathcal{N}_k(\mathbf{x}_i)$ contains the $k$ nearest sites, $m_j$
  accumulates their training evidence, and $\tau_b$ is the bandwidth.
  
  Using the same support weights, we aggregate the descriptors and their
  consistency statistics as
  
  \begin{equation}
      \mathbf{z}_j
      =
      \operatorname{Norm}\!\left(
      \frac{\sum_{i\in\Omega_c}b_{ij}\mathbf{d}_i}
           {m_j+\epsilon}\right),
      \;
      \rho_j=\sqrt{o_j}\exp(-v_j/\tau_\rho).
      \label{eq:scf_prototype_reliability}
  \end{equation}
  
  Here $\operatorname{Norm}$ denotes $\ell_2$ normalization, $v_j$ is the
  non-negative weighted descriptor variance, $\tau_\rho$ controls its penalty,
  and $\epsilon>0$ is a stabilizer used throughout. Hence $\rho_j$ combines
  training-observation support and descriptor consistency. Constructed once
  and kept fixed, SCF makes these regional regularities queryable at test
  time. Carrier and variance details are in the supplement.

  \subsection{SCF Query for Instance-Specific NOCS Prediction}
  \label{sec:scf_query}
  
  \paragraph{Observation-to-field transport.}
  Because semantics identify a neighborhood rather than a unique site, each
  observed point softly queries SCF. Fusing point, image, and camera-space
  positional features gives $\mathbf{f}_i$, while site $j$ is embedded as
  $\mathbf{e}_j=\phi_z(\mathbf{z}_j)+\phi_q(\mathbf{q}_j)$. Stacked
  cross-attention~\cite{vaswani2017attention} produces the final head-averaged association
  
  \begin{equation}
    \begin{aligned}
      \ell^{r}_{ij}
      &=
      \frac{(\mathbf{Q}^{r}_i)^{\top}\mathbf{K}^{r}_j}{\sqrt{d_h}}
      +\lambda_\rho\log(\rho_j+\epsilon),\\
      A_{ij}
      &=
      \operatorname{AvgHead}_{r}
      \operatorname{Softmax}_{j}(\ell^{r}_{ij}).
    \end{aligned}
      \label{eq:point_field_attention}
  \end{equation}
  
  where $\mathbf{Q}^{r}_i$ and $\mathbf{K}^{r}_j$ are head-$r$ projections,
  $d_h$ is the head dimension, and $\lambda_\rho$ biases retrieval toward
  reliable sites. Thus
  $\mathbf{A}_i=\{A_{ij}\}_{j=1}^{K}$ is a soft field association, not a
  coordinate. The residual updates produce a field-enhanced point feature
  $\mathbf{h}_i$ that retains the observation while incorporating retrieved
  field context.
  
  \paragraph{Instance-specific NOCS prediction.}
  The learned transport also retrieves a canonical region summary, while a
  separate observation-conditioned head predicts the instance-specific
  coordinate:
  
  \begin{equation}
      \bar{\mathbf{q}}_i=\sum_j A_{ij}\mathbf{q}_j,
      \qquad
      \hat{\mathbf{x}}_i
      =\psi_x\!\left(
      \mathbf{f}_i,\mathbf{h}_i,
      \phi_p(\mathbf{p}_i),\phi_q(\bar{\mathbf{q}}_i)\right).
      \label{eq:scf_query_prediction}
  \end{equation}
  
  Here $\bar{\mathbf{q}}_i$ summarizes the queried canonical region, whereas
  the observation-conditioned head predicts $\hat{\mathbf{x}}_i$; the latter
  need not coincide with $\bar{\mathbf{q}}_i$ or any site. Thus, SCF supplies
  regional category evidence, while the observation resolves the
  instance-specific coordinate.
  
  \paragraph{Field-semantic supervision.}
  To supervise regional retrieval without treating sites as coordinate
  labels, ground-truth $\mathbf{x}_i$ defines a reliability-weighted local
  target with bandwidth $\tau_m$:
  
  \begin{equation}
    \begin{aligned}
      T^{\star}_{ij}
      &\propto
      \mathbb{I}[j\in\mathcal{N}_{k}(\mathbf{x}_i)]
      \rho_j
      \exp\!\left(
      -\frac{\lVert\mathbf{x}_i-\mathbf{q}_j\rVert_2^2}{\tau_m}\right),\\
      \sum_j T^\star_{ij}&=1 .
    \end{aligned}
      \label{eq:target_field_distribution}
  \end{equation}
  
  The proportional weights are normalized over the field. Let
  $\mathbf{z}^{\star}_i=\operatorname{Norm}
  (\sum_jT^{\star}_{ij}\mathbf{z}_j)$,
  $\rho_i^\star=\sum_jT^{\star}_{ij}\rho_j$, and
  $\hat{\mathbf{z}}_i=\operatorname{Norm}(\psi_z(\mathbf{h}_i))$. The
  field-enhanced semantic prediction is supervised by

  \begin{equation}
      \mathcal{L}_{\mathrm{sem}}
      =
      \frac{\sum_i\rho_i^\star
      [1-\cos(\hat{\mathbf{z}}_i,\mathbf{z}^{\star}_i)]}
           {\sum_i\rho_i^\star+\epsilon}.
      \label{eq:scf_semantic_loss}
  \end{equation}

  Thus, $\mathcal{L}_{\mathrm{sem}}$ supervises the correct regional evidence,
  whereas the dense NOCS loss supervises the instance-specific coordinate
  $\hat{\mathbf{x}}_i$. The association $\mathbf{A}_i$ and its derived
  statistics retain the origin, concentration, and reliability of the field
  evidence supporting that coordinate.

  \subsection{Evidence-Aligned Camera--NOCS Projection}
  \label{sec:evidence_projection}
  
  The preceding stage produces both a dense camera--NOCS correspondence
  $(\mathbf{p}_i,\hat{\mathbf{x}}_i)$ and the SCF evidence that supports it.
  Passing only the predicted coordinates to pose recovery would discard this
  evidence. We therefore use one shared projection to form a compact pair set.
  
  We collect the associated feature and field evidence as
  $\mathbf{u}_i=[\bar{\mathbf{q}}_i,\mathbf{f}_i,\mathbf{A}_i,
  \xi_i,\varrho_i]$, where
  $\xi_i=1-H(\mathbf{A}_i)/\log K$ is the transport concentration and
  $\varrho_i=\sum_jA_{ij}\rho_j$ is the expected field reliability.
  Here $H$ is entropy. Around each camera-space anchor $a$, normalized
  projection weights $\alpha_{ai}$ over a neighborhood $\mathcal{V}_a$ favor
  nearby points with compatible field queries. A detached auxiliary pose
  reference provides a geometric cue for point-support prediction, which
  guides anchor selection and projection. Its rotation also orients the
  camera-space relation edges. The supplement describes the support
  predictor and its supervision. The same projection weights aggregate
  camera geometry, predicted NOCS, and field evidence.
  
  \begin{equation}
      \begin{aligned}
        \relax[\tilde{\mathbf{p}}_a,\tilde{\mathbf{x}}_a,\tilde{\mathbf{u}}_a]
        &=
        \sum_{i\in\mathcal{V}_a}\alpha_{ai}
        [\mathbf{p}_i,\hat{\mathbf{x}}_i,\mathbf{u}_i],\\
        \sum_{i\in\mathcal{V}_a}\alpha_{ai}&=1.
      \end{aligned}
      \label{eq:evidence_aligned_pair}
  \end{equation}
  
  Hence $(\tilde{\mathbf{p}}_a,\tilde{\mathbf{x}}_a)$ and
  $\tilde{\mathbf{u}}_a$ are computed from the same weighted dense
  neighborhood. This preserves pair--evidence identity at the
  correspondence-to-pose interface.
  We use $\tilde{\mathbf{f}}_a$, $\tilde{\xi}_a$, and
  $\tilde{\varrho}_a$ for the projected feature, concentration, and field
  reliability. Anchor selection and projection kernels are detailed in the
  supplement.

  \subsection{Field-Guided Pair Calibration and Pose Recovery}
  \label{sec:pair_calibration}
  \label{sec:pose_recovery}
  
  We predict a continuous weight for each camera--NOCS pair from local
  geometric compatibility, aligned field reliability, and global set context.

  \paragraph{Local pair compatibility.}
  A single similarity transformation should induce compatible relative
  structures in camera and NOCS space. For each neighbor
  $b\in\mathcal{G}_a$, we form
  $\Delta\tilde{\mathbf{p}}_{ab}
  =\tilde{\mathbf{p}}_b-\tilde{\mathbf{p}}_a$ and
  $\Delta\tilde{\mathbf{x}}_{ab}
  =\tilde{\mathbf{x}}_b-\tilde{\mathbf{x}}_a$. An edge token
  $\mathbf{e}_{ab}$ encodes their directional, angular, and relative-length
  relations together with the projected feature and field statistics
  $\boldsymbol{\chi}_a=[\tilde{\xi}_a,\tilde{\varrho}_a]$. Thus each edge
  describes local geometric compatibility conditioned on aligned field
  evidence.

  \paragraph{Field-guided pair calibration.}
  To retain field confidence during set-level reasoning, we use the
  concentration and expected reliability attached to each pair to modulate
  relation aggregation. Let
  $c_a^{f}=\tilde{\xi}_a\tilde{\varrho}_a$ summarize the SCF support attached
  to pair $a$, and
  $\eta_{ab}=\sqrt{c_a^{f}c_b^{f}}$ denote relation reliability. It controls
  both local relation aggregation and global context pooling:
  
  \begin{equation}
      \begin{aligned}
      \beta_{ab}
      &=
      \frac{\eta_{ab}}
           {\sum_{l\in\mathcal{G}_a}\eta_{al}+\epsilon},\\
      \lambda_a
      &=
      \frac{1}{|\mathcal{G}_a|}
      \sum_{b\in\mathcal{G}_a}\eta_{ab},\\
      \mathbf{v}_a
      &=
      \phi_v\!\left[
      \tilde{\mathbf{f}}_a,\boldsymbol{\chi}_a,
      \sum_b\beta_{ab}\mathbf{e}_{ab},
      \max_b(\eta_{ab}\mathbf{e}_{ab})
      \right],\\
      \mathbf{g}^{0}
      &=\operatorname{Pool}_{\lambda}(\{\mathbf{v}_l\}),
      \qquad
      \mathbf{g}_a=\phi_g([\mathbf{v}_a,\mathbf{g}^{0}]).
      \end{aligned}
      \label{eq:field_guided_relation_aggregation}
  \end{equation}
  
  The weighted mean and gated max retain complementary local relations,
  while $\operatorname{Pool}_{\lambda}$ provides field-reliability-weighted
  set context; $\phi_v$ and $\phi_g$ are learned projections. Thus
  $\mathbf{g}_a$ describes pair $a$ through both reliability-weighted
  neighbors and the full pair set.
  
  The field supplies the base reliability $\lambda_a$, while the local--global
  token $\mathbf{g}_a$ predicts a bounded correction $\delta_a$. Their product
  is the final pose-utility weight:
  
  \begin{equation}
      \begin{aligned}
      \delta_a
      &=
      r_w+(1-r_w)\,2\operatorname{Sigmoid}(g_w(\mathbf{g}_a)),
      \\
      w_a&=\lambda_a\delta_a .
      \end{aligned}
      \label{eq:pair_reliability_correction}
  \end{equation}
  
  Here $g_w$ is a scalar head and $0<r_w\leq 1$, which gives
  $\delta_a\in[r_w,2-r_w]$. Low field reliability $\lambda_a$ yields a
  small final weight $w_a$. The supplement details the relation descriptors
  and pooling.
  
  \paragraph{Weighted pose recovery.}
  The final pose is recovered from the calibrated camera--NOCS pairs by
  
  \begin{equation}
      (\mathbf{R},\mathbf{t},\sigma)
      =
      \operatorname*{arg\,min}_{\substack{\mathbf{R}\in SO(3)\\\mathbf{t}\in\mathbb{R}^3,\,\sigma>0}}
      \sum_a w_a
      \left\lVert
      \tilde{\mathbf{p}}_a-
      (\sigma\tilde{\mathbf{x}}_a\mathbf{R}^{\top}+\mathbf{t})
      \right\rVert_2^2 .
      \label{eq:weighted_similarity_pose}
  \end{equation}
  
  Weighted Kabsch/Umeyama~\cite{kabsch1976solution,umeyama1991least} gives a differentiable closed-form solution. Field
  evidence within this solver affects the pair weights, while the aligned
  camera--NOCS coordinates determine the fitted transformation. A lightweight
  category-conditioned aspect head converts $\sigma$ into anisotropic size
  $\mathbf{s}$ without completing shape or modifying rotation and translation.

  \subsection{Training Objectives and Inference}
  \label{sec:training_objectives}
  
  The core training objective is
  
  \begin{equation}
      \mathcal{L}_{\mathrm{core}}
      =
      \lambda_p\mathcal{L}_{\mathrm{pose}}
      +\lambda_n\mathcal{L}_{\mathrm{nocs}}
      +\lambda_s\mathcal{L}_{\mathrm{sem}} .
      \label{eq:core_loss}
  \end{equation}
  
  The dense NOCS loss resolves instance-specific coordinates, the semantic
  loss aligns regional evidence, and the symmetry-aware pose-and-size loss
  trains set-level recovery. Exact losses and auxiliary training details are
  provided in the supplement.
  
  At inference, Field2Pose queries the fixed SCF and applies
  evidence-aligned shared projection, field-guided pair calibration, and
  weighted $\operatorname{Sim}(3)$ recovery in one forward pass, without
  ground-truth geometry or a test-instance CAD model. It uses neither hard
  correspondence filtering nor shape completion.

\begin{table*}[t]
    \centering
    \small
    \setlength{\tabcolsep}{4.2pt}
    \begin{tabular}{lcccccc}
        \toprule
        Method
        & IoU50 & IoU75
        & $5^\circ2$\,cm & $5^\circ5$\,cm
        & $10^\circ2$\,cm & $10^\circ5$\,cm \\
        \midrule
        VI-Net~\cite{lin2023vinet}
        & 56.4 & -- & 8.4 & 10.3 & 20.5 & 29.1 \\
        SecondPose~\cite{chen2024secondpose}
        & 66.1 & -- & 11.0 & 13.4 & 25.3 & 35.7 \\
        AG-Pose~\cite{lin2024agpose}
        & 76.9 & 53.0 & 21.3 & 22.1 & 51.3 & 54.3 \\
        SpherePose~\cite{ren2025learning}
        & 72.2 & -- & 19.3 & \underline{25.9} & 40.9 & 55.3 \\
        SpotPose~\cite{ren2025spotpose}
        & 77.0 & -- & 23.8 & 24.5 & 52.3 & 54.8 \\
        GCE-Pose~\cite{li2025gcepose}
        & 79.2 & \underline{60.6} & 24.8 & 25.7
        & \underline{55.4} & 58.4 \\
        DecomPose~\cite{gao2026decompose}
        & 79.4 & 56.3 & \underline{25.4} & \underline{25.9}
        & 54.2 & \underline{58.9} \\
        CleanPose~\cite{lin2025cleanpose}
        & 79.8 & 53.9 & 22.4 & 24.1 & 51.6 & 56.5 \\
        TSM-Pose~\cite{liu2026tsmpose}
        & -- & -- & 23.6 & 25.1 & 53.2 & 57.8 \\
        MemPose~\cite{lin2026mempose}
        & \textbf{81.5} & 56.4 & 23.1 & -- & 52.6 & 57.3 \\
        \midrule
        \textbf{Field2Pose}
        & \underline{80.7} & \textbf{60.9}
        & \textbf{29.6} & \textbf{30.9}
        & \textbf{56.5} & \textbf{59.6} \\
        \bottomrule
    \end{tabular}
    \caption{Comparison with state-of-the-art methods on HouseCat6D using
    single-view RGB-D input. Results are mAP (\%); bold and underlined values
    denote the best and second-best results, respectively, and a dash denotes
    an unreported metric.}
    \label{tab:housecat_main}
\end{table*}

\section{Experiments}
\label{sec:experiments}

\subsection{Experimental Setup}
\label{sec:experimental_setup}

\paragraph{Datasets and evaluation.}
We primarily evaluate on HouseCat6D~\cite{jung2024housecat6d}, a challenging
real-world RGB-D benchmark containing ten household categories, unseen
instances, diverse viewpoints, and severe occlusion. We use its complete
public test split of 2,929 images. We additionally evaluate on
REAL275~\cite{wang2019normalized}, using the standard CAMERA25 and REAL
training splits. Category carriers and SCFs
are constructed only from the corresponding training data; no test-instance
CAD model is used.

Following prior work~\cite{lin2024agpose,ren2025spotpose}, we report mean
average precision under the $5^\circ2$\,cm, $5^\circ5$\,cm,
$10^\circ2$\,cm, and $10^\circ5$\,cm criteria. We also report 3D IoU at
thresholds of 50\% and 75\% for joint pose-and-size evaluation. Symmetric
categories follow the official protocols. HouseCat6D uses the benchmark
instance masks and category labels. On REAL275, we use provided Mask R-CNN
detections~\cite{maskrcnn}, following the standard evaluation pipeline.

\paragraph{Implementation details.}
Each RGB crop is resized to $224\times224$, and 1,024 depth points are sampled
from the segmented object. A frozen DINOv2 encoder extracts point-aligned
visual descriptors. Following prior work~\cite{lin2024agpose,ren2025spotpose},
we adopt PointNet++~\cite{qi2017pointnet++} as the 3D point-cloud
encoder. Each category-specific SCF contains 512 canonical sites with
128-dimensional descriptor prototypes. The dense correspondences are
projected into 24 shared camera--NOCS pairs, over which we construct a
16-nearest-neighbor graph for local relation encoding. The training objective
combines dense NOCS, regional semantic, and pose-and-size supervision. On
HouseCat6D, we train for 150 epochs using Adam~\cite{kingma2017adam}, with
batch size 32, a peak learning rate of $5\times10^{-4}$, and a warmup cosine
schedule. We use seed 1 and the scheduled epoch-150 checkpoint. We report
mean pointwise $\ell_2$ NOCS error, with ``Sym.'' accounting for continuous $y$-axis symmetry.

\subsection{Comparison with State-of-the-Art Methods}
\label{sec:sota_comparison}

\paragraph{Results on HouseCat6D.}
Field2Pose achieves the best IoU75 and all four pose metrics on HouseCat6D
(Table~\ref{tab:housecat_main}),
with its largest gains over the best previously reported results at the
$5^\circ$ thresholds.

\begin{table}[t]
    \centering
    \small
    \setlength{\tabcolsep}{1.35pt}
    \begin{tabular}{@{}lcccccc@{}}
        \toprule
        Method
        & IoU50 & IoU75
        & $5^\circ2$\,cm & $5^\circ5$\,cm
        & $10^\circ2$\,cm & $10^\circ5$\,cm \\
        \midrule
        VI-Net
        & -- & -- & 50.0 & 57.6 & 70.8 & 82.1 \\
        SecondPose
        & -- & -- & 56.2 & 63.6 & 74.7 & 86.0 \\
        AG-Pose
        & \textbf{84.1} & 80.1 & 57.0 & 64.6 & 75.1 & 84.7 \\
        KeyPose
        & -- & 80.8 & 57.7 & 66.0 & 78.8 & 88.0 \\
        SpherePose
        & 84.0 & 79.0 & 58.2 & 67.4 & 76.2 & 88.2 \\
        SpotPose
        & \textbf{84.1} & \textbf{81.2} & 59.7 & 64.8 & 81.5 & 88.2 \\
        GCE-Pose
        & \textbf{84.1} & 79.8 & 57.0 & 65.1 & 75.6 & 86.3 \\
        CleanPose
        & -- & -- & 61.7 & 67.6 & 78.3 & 86.3 \\
        DecomPose
        & \textbf{84.1} & 81.1 & 61.2 & 67.9 & 79.2 & 87.5 \\
        TSM-Pose
        & -- & -- & \textbf{62.4} & \textbf{68.5} & 81.5 & 88.7 \\
        MemPose
        & -- & 81.0 & 59.9 & 67.7 & 79.0 & -- \\
        \midrule
        \textbf{Field2Pose}
        & \textbf{84.1} & 81.0 & 61.5 & 67.5 & \textbf{81.8} & \textbf{89.4} \\
        \bottomrule
    \end{tabular}
    \caption{Comparison with state-of-the-art RGB-D methods on REAL275.
    Results are mAP (\%); a dash denotes an unreported or
    protocol-incomparable metric.}
    \label{tab:real275_transfer}
\end{table}

\paragraph{Results on REAL275.}
On REAL275, Field2Pose achieves the best results under both $10^\circ$
criteria and remains competitive on the other metrics
(Table~\ref{tab:real275_transfer}). These results show that the SCF and
field-guided recovery principles remain effective on REAL275.

\subsection{Analysis of the Semantic Canonical Field}
\label{sec:scf_analysis}
\label{sec:ablation_studies}

We first examine whether SCF improves canonical correspondence; the
subsequent fixed-NOCS analysis then isolates how these correspondences are
used during recovery.

\paragraph{Canonical correspondence quality.}
We compare the full SCF with variants using geometry only, no semantic
supervision, or shuffled prototypes. Geometry-only tests whether the canonical
carrier alone suffices, while shuffling retains descriptor content but breaks
its canonical association.

\begin{table}[t]
    \centering
    \small
    \setlength{\tabcolsep}{1.4pt}
    \begin{tabular}{@{}lccccc@{}}
        \toprule
        & \multicolumn{2}{c}{NOCS error $\downarrow$}
        & \multicolumn{3}{c}{Pose mAP $\uparrow$} \\
        \cmidrule(lr){2-3}\cmidrule(lr){4-6}
        Variant & Mean & Sym. & IoU75
        & $5^\circ2$\,cm & $5^\circ5$\,cm \\
        \midrule
        Geometry-only field
        & 0.1716 & 0.1364 & 60.3 & 26.7 & 27.8 \\
        w/o semantic supervision
        & 0.1668 & 0.1310 & 54.4 & 23.0 & 24.6 \\
        Shuffled SCF prototypes
        & 0.1616 & 0.1246 & 58.3 & 25.5 & 26.6 \\
        Full model
        & \textbf{0.1583} & \textbf{0.1211}
        & \textbf{60.9} & \textbf{29.6} & \textbf{30.9} \\
        \bottomrule
    \end{tabular}
    \caption{Effect of semantic evidence and canonical organization on
    HouseCat6D. Geometry-only field retains the canonical carrier without
    visual descriptor prototypes; ``Sym.'' denotes symmetry-aware mean
    NOCS error.}
    \label{tab:scf_correspondence_ablation}
    \label{tab:scf_housecat_error_profile}
\end{table}

With the full model from Table~\ref{tab:housecat_main}, the symmetry-aware
mean NOCS error is 0.1211, compared with 0.1364 for the geometry-only field
(Table~\ref{tab:scf_correspondence_ablation}). Shuffling the prototypes
increases the error to 0.1246 and lowers $5^\circ5$\,cm AP from 30.9 to 26.6.
Notably, the variant without semantic supervision attains lower NOCS error
than geometry-only but worse pose, illustrating that end-to-end variants need
not rank monotonically by pointwise correspondence quality. This motivates the
fixed-NOCS control below.

\subsection{The Correspondence-to-Pose Gap}
\label{sec:correspondence_pose_gap}

\paragraph{Fixed-NOCS intervention.}
We use the checkpoint from Table~\ref{tab:housecat_main} and draw
deterministic observation samples for this analysis. The first three
interventions keep dense NOCS and the 24 projected camera--NOCS pairs
fixed and change the weights at inference. The all-observed-pairs
variant fits the dense correspondences directly, changing the number and
membership of the pairs as well as their aggregation.

\begin{table}[t]
    \centering
    \small
    \setlength{\tabcolsep}{1.8pt}
    \begin{tabular}{@{}lcccc@{}}
        \toprule
        Intervention & $\Delta$IoU75
        & $\Delta 5^\circ2$\,cm & $\Delta 5^\circ5$\,cm
        & $\Delta 10^\circ5$\,cm \\
        \midrule
        Correction fixed to 1
        & $-2.1$ & $-1.1$ & $-1.6$ & $-1.2$ \\
        Field reliability disabled
        & $-5.2$ & $-1.1$ & $-1.4$ & $-0.8$ \\
        Uniform pair weights
        & $-12.6$ & $-5.9$ & $-6.2$ & $-5.5$ \\
        All observed pairs
        & $-1.4$ & $-1.1$ & $-1.2$ & $-1.5$ \\
        \bottomrule
    \end{tabular}
    \caption{Fixed-NOCS recovery interventions on HouseCat6D. Entries report
    mAP changes relative to field-guided calibration under identical
    deterministic observation samples. The first three interventions use
    the same 24 projected pairs.}
    \label{tab:support_projection_intervention}
\end{table}

Table~\ref{tab:support_projection_intervention} evaluates the field reliability
and learned correction on the same projected pairs. Fixing the correction
to one leaves the base reliability as the pair weight. Disabling field
reliability uses the learned correction, and uniform weighting gives each
pair the same weight.

\paragraph{Category-wise calibration.}
With dense NOCS and projected pairs fixed, field-guided calibration improves
IoU75, $5^\circ5$\,cm, and $10^\circ5$\,cm AP over uniform weighting in all
ten HouseCat6D categories. The gains at $5^\circ5$\,cm range from 0.13 to
22.65 percentage points.

\begin{figure}[t]
    \centering
    \includegraphics[width=\linewidth]{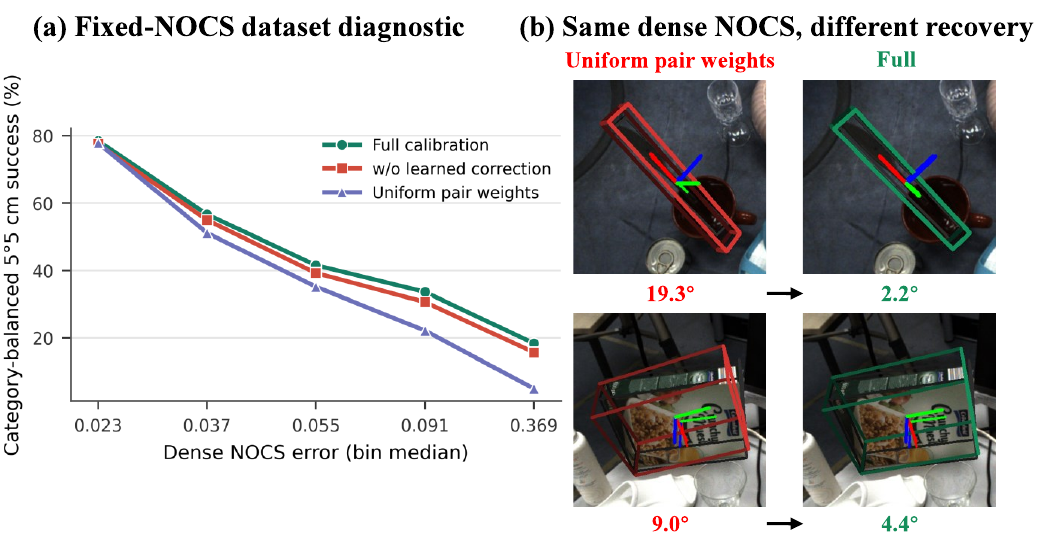}
    \caption{Fixed-NOCS analysis of the correspondence-to-pose gap.
    (a) Category-balanced $5^\circ5$\,cm success across equal-count,
    symmetry-aware NOCS-error bins with dense NOCS and sparse pairs fixed.
    (b) The same NOCS yields different poses under uniform weighting (red) and
    field-guided calibration (green); black boxes denote ground truth, and
    numbers indicate rotation errors.}
    \label{fig:fixed_nocs_gap}
\end{figure}

\paragraph{Fixed-NOCS evidence.}
In Figure~\ref{fig:fixed_nocs_gap}, field-guided calibration improves
category-balanced $5^\circ5$\,cm success over uniform weighting in every
NOCS-error bin, including the lowest-error group. In both examples,
calibration brings the rotation error below $5^\circ$ with the same NOCS
predictions and projected pairs.

\subsection{Analysis of Field-Guided Recovery}
\label{sec:recovery_analysis}

\paragraph{Recovery components and endpoint.}
We further train matched variants with field reliability or the learned
correction disabled throughout training, and replace field-guided recovery
with a pooled pose head to examine the complete recovery endpoint.

\begin{table}[t]
    \centering
    \small
    \setlength{\tabcolsep}{2.1pt}
    \begin{tabular}{@{}lcccc@{}}
        \toprule
        Variant & IoU75
        & $5^\circ2$\,cm & $5^\circ5$\,cm
        & $10^\circ5$\,cm \\
        \midrule
        Trained w/o learned correction
        & 56.6 & 23.3 & 24.1 & 54.0 \\
        Trained w/o field reliability
        & 57.5 & 25.8 & 26.7 & 56.3 \\
        SCF + pooled pose head
        & 58.8 & 27.4 & 28.9 & \textbf{59.8} \\
        Full Field2Pose
        & \textbf{60.9} & \textbf{29.6} & \textbf{30.9} & 59.6 \\
        \bottomrule      
    \end{tabular}
    \caption{Matched trained ablations of field-guided recovery on
    HouseCat6D. The full result matches Table~\ref{tab:housecat_main}.}
    \label{tab:recovery_stage_ablation}
\end{table}

In the retrained variants (Table~\ref{tab:recovery_stage_ablation}),
removing either field reliability or the learned correction lowers pose AP.
Field2Pose improves over the pooled pose head by 2.2 and 2.0 mAP points at
$5^\circ2$\,cm and $5^\circ5$\,cm, respectively. The pooled head leads by
0.2 points at $10^\circ5$\,cm.

\paragraph{Reference-oriented relations.}
Retraining with relation edges in camera coordinates while retaining the
geometric cue for point support lowers mAP from 29.6 to 27.9 at
$5^\circ2$\,cm and from 30.9 to 28.8 at $5^\circ5$\,cm.

\paragraph{Inference cost.}
We profile an optimized inference implementation of the HouseCat6D model
from Table~\ref{tab:housecat_main} on an NVIDIA RTX 4090 with one object
crop per forward pass. The model averages 22.58\,ms per crop and uses
328.8\,MiB of peak allocated GPU memory. We time 300 synchronized forward
passes after 50 warm-up iterations, including feature extraction and pose
recovery. The serialized HouseCat6D field bank occupies 2.81\,MiB and is
built offline.

\section{Conclusion}
\label{sec:conclusion}

We presented Field2Pose, a category-level 6D object pose estimation framework
that carries training-derived canonical evidence from correspondence prediction
into pose recovery. Its Semantic Canonical Field (SCF) aggregates visual
descriptor prototypes and training support reliability at fixed canonical
sites, providing queryable regional evidence for instance-specific NOCS
prediction. An evidence-aligned shared projection preserves pair--evidence
identity, while field-guided continuous calibration weights camera--NOCS pairs
for differentiable $\operatorname{Sim}(3)$ recovery. Experiments show that SCF
improves dense correspondence and strict pose accuracy, while fixed-NOCS
interventions reveal that identical correspondences can yield different poses
under different recovery strategies, exposing the correspondence-to-pose gap.
Field2Pose achieves the best IoU75 and all four rotation--translation criteria
on HouseCat6D. These results show that canonical evidence should remain
queryable during correspondence prediction and aligned with camera--NOCS pairs
during pose recovery.

\section*{Acknowledgments}
This work was supported in part by the National Natural Science Foundation
of China (Grant No.~62676384) and by the Opening Project of the State Key
Laboratory of General Artificial Intelligence, BIGAI/Peking University,
Beijing, China (Project No.~SKLAGI2025OP25).

\bibliography{aaai2027}
\end{document}